\documentclass[10pt,twocolumn,letterpaper]{article}
\PassOptionsToPackage{table}{xcolor}
\usepackage[pagenumbers]{cvpr}
\usepackage[T1]{fontenc}
\usepackage{microtype}
\usepackage{mathtools}
\newcommand{\model}{Parallax}

\definecolor{cvprblue}{rgb}{0.21,0.49,0.74}
\usepackage[breaklinks,colorlinks,allcolors=cvprblue]{hyperref}

\usepackage{multirow}
\usepackage{booktabs}

\usepackage{array}

\usepackage{tabularx}
\newlength\savewidth

\newcolumntype{x}[1]{>{\centering\arraybackslash}p{#1pt}}
\newcolumntype{y}[1]{>{\raggedright\arraybackslash}p{#1pt}}
\newcolumntype{z}[1]{>{\raggedleft\arraybackslash}p{#1pt}}

\definecolor{deemph}{gray}{0.6}
\definecolor{baselinecolor}{gray}{0.9}

\usepackage{colortbl}

\definecolor{nvscolor}{HTML}{493B91}
\definecolor{ipscolor}{HTML}{E1754B}
\definecolor{vpscolor}{HTML}{3186A0}

\usepackage{graphicx}

\newcommand{\categorydot}[1]{%
  \textcolor{#1}{%
    \raisebox{-0.4ex}{\scalebox{1.5}{\textbullet}}%
  }%
}

\newcommand{\nvsdot}{\categorydot{nvscolor}}
\newcommand{\ipsdot}{\categorydot{ipscolor}}
\newcommand{\vpsdot}{\categorydot{vpscolor}}

\renewcommand{\paragraph}[1]{\vspace{1.25mm}\noindent\textbf{#1}}

\usepackage{fontawesome5}
\newcommand{\singleframe}{\faCamera}
\definecolor{gdnblue}{RGB}{15,65,255}
\providecommand{\pcol}[1]{{\color{gdnblue}#1}}

\usepackage{algorithm}
\usepackage{algpseudocode}

\algrenewcommand\algorithmiccomment[1]{%
  \hfill\textcolor{gray}{\(\triangleright\) \textit{#1}}}

\usepackage{pifont}

\newcommand{\mainBestCell}[1]{\cellcolor[HTML]{DAF0E3}#1}
\newcommand{\mainSecondCell}[1]{\cellcolor[HTML]{EAF6EE}#1}
\newcommand{\mainThirdCell}[1]{\cellcolor[HTML]{F4FBF7}#1}
\definecolor{codepink}{HTML}{BC2877}

\title{Parallax: Streaming Polyp Segmentation via Spatial and Temporal References}
\newcommand{\codeurl}{https://github.com/yuyanzz/parallax}
\newcommand{\codeline}{\ifdefempty{\codeurl}
  {\textcolor{codepink}{\texttt{https://github.com/yuyanzz/parallax}}}
  {\href{\codeurl}{\textcolor{codepink}{\expandafter\nolinkurl\expandafter{\codeurl}}}}}
\author{Yuyan Zhang$^{1}$\qquad Lei Zhang$^{1}$\qquad Maozhe Li$^{1}$\qquad Bowen Du$^{1}$\\[2pt]
Yangqin Feng$^{2}$\qquad Xu Zhang$^{1}$\qquad Yan Wang$^{1}$\\[5pt]
{\normalsize $^1$Sichuan University \qquad $^2$Singapore Eye Research Institute}\\[3pt]
{\normalsize Code: \codeline}}

\hypersetup{pdftitle={Parallax: Streaming Polyp Segmentation via Spatial and Temporal References},pdfauthor={Yuyan Zhang, Lei Zhang, Maozhe Li, Bowen Du, Yangqin Feng, Xu Zhang, Yan Wang},bookmarksnumbered=true}

\begin{document}
\maketitle
\begin{abstract}
Online video polyp segmentation is challenging because polyps often exhibit subtle appearance differences from surrounding mucosa, and these differences must be tracked across frames despite camera motion and illumination changes. Existing methods typically strengthen frame-wise features or aggregate temporal context, but do not explicitly connect local appearance contrast with its persistence over time. Rather than designing intricate feature extractors or complex temporal aggregators, we formulate online video polyp segmentation directly around these two comparisons. We present \model{}, a streaming segmentation framework built on a Spatial Reference and a Temporal Reference. Within each frame, the Spatial Reference estimates a feature distribution from predicted contextual regions and represents each location by its standardized deviation from this distribution. Across frames, the Temporal Reference transports a fixed-size matrix state via local correspondences and updates it through a Protected Delta rule, which projects queries, keys, and erase directions onto the subspace orthogonal to the reference direction, reducing interference from dominant contextual responses and preserving discriminative cues in memory. Notably, even the single-frame baseline equipped only with the Spatial Reference outperforms previous video polyp segmentation methods that exploit temporal context. With both references, \model{} achieves 88.06\% Dice on challenging SUN-SEG-Hard subset, while running at 85.5 images/s, approximately 2× the throughput of STDDNet and 4× that of SALI, with constant memory overhead independent of video length.
\end{abstract}

\section{Introduction}
\label{sec:intro}

\begin{figure}[t]
    \centering
    \includegraphics[width=\columnwidth]{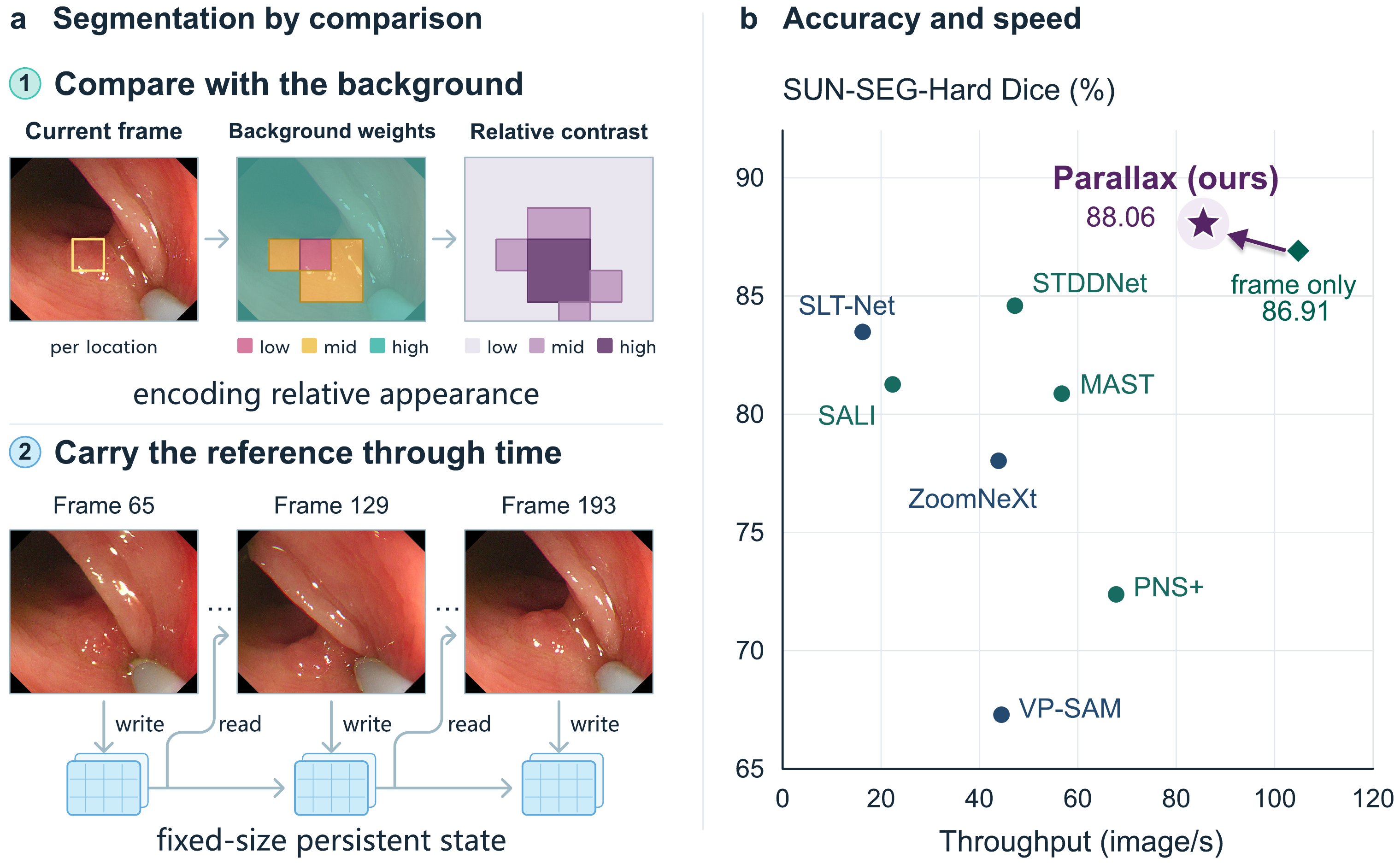}
    \caption{
    \textbf{Segmentation by comparison.}
    \textbf{(Left)} Background-weighted statistics express each region
    relative to the surrounding tissue. A persistent state extends
    this comparison across frames with fixed memory capacity.
    \textbf{(Right)} Accuracy and prediction speed on SUN-SEG-Hard.
    }
    \label{fig:teaser}
\end{figure}

Video polyp segmentation delineates polyps in colonoscopy sequences to support real-time lesion assessment during examination~\cite{ji2022video}. To be useful during the procedure, the segmentation must keep pace with the live video feed. We study this task in the online streaming setting, where a model processes incoming frames sequentially and predicts a binary mask for each frame using only the current observation and a compact state summarizing past frames.
Predictions must be generated causally as each frame arrives, without access to future frames or a manually supplied first-frame mask.
This setting requires distinguishing subtle lesions from visually similar mucosa while coping with rapid camera motion, illumination shifts, and motion blur.

Existing approaches address these challenges by designing increasingly specialized spatial and temporal modules.
Image segmentation models aggregate multi-scale features or apply context attention to resolve ambiguous boundaries~\cite{kim2021uacanet,pang2024zoomnext}, while video polyp segmentation methods extend these representations across frames through anchor-neighbor aggregation~\cite{ji2022video} or dynamic feature extractors~\cite{chen2025stddnet}.
In general video object segmentation, memory-based methods instead maintain feature banks across time and retrieve relevant context via dense space--time matching~\cite{cheng2022xmem,cheng2024cutie,ravi2025sam,liu2025livos}.
While these approaches explore ever more elaborate feature transformations and temporal aggregators, they largely process visual features in isolation from the reference against which a lesion is judged.

A polyp in video, however, can be defined by two simple relations: \emph{how it differs from surrounding tissue, and how that difference persists over time.}
Within a single frame, the same color or texture can characterize a lesion in one sequence and normal mucosa in another under different lighting; surrounding background features therefore provide the necessary baseline for interpreting any candidate location.
Across frames, propagating information through a compact recurrent state faces a similar calibration challenge: camera motion shifts spatial coordinates between observations, and dominant background responses can gradually overwrite subtle foreground cues during recurrent updates.
The core problem is not to engineer more intricate feature extractors, but to make both spatial and temporal references explicit: local appearance should be measured relative to the current image's background distribution, and temporal memory should be transported and updated without contamination from background signals.

Based on this principle, we present \model{}, a streaming segmentation framework built around a \emph{Spatial Reference} and a \emph{Temporal Reference}.
Given an input frame, the spatial pathway extracts multi-scale features and predicts a background probability map.
The Spatial Reference then summarizes the predicted background by its whole-image mean and variance, encoding each location simply by its standardized departure from this distribution.
Across frames, the Temporal Reference maintains a spatially indexed, fixed-size matrix state.
For each arriving frame, it transports and decays the previous state into the current coordinate system via learned local correspondences, reads out a temporal feature correction, and updates the state using a \emph{Protected Delta Rule}.
By projecting memory queries, keys, and erase directions onto the subspace orthogonal to the current background direction, this update rule prevents dominant background responses from overwriting foreground history.
The resulting temporal correction is decoded by the shared mask decoder in a causal read--predict--write cycle, requiring constant memory regardless of video duration.

We evaluate \model{} on SUN-SEG~\cite{ji2022video}, CVC-ClinicDB~\cite{bernal2015wm}, PolypGen~\cite{ali2023multi}, and Kvasir-SEG~\cite{jha2019kvasir}.
Remarkably, our single-frame variant equipped only with the Spatial Reference already outperforms existing video polyp segmentation methods that rely on temporal context.
This result suggests that much of the architectural complexity in prior temporal and domain-specific designs compensates for an uncalibrated spatial representation.
Enabling the Temporal Reference consistently improves performance further across all video subsets, reaching 88.06\% Dice on SUN-SEG-Hard at 85.50 images/s, running $2\times$ to $4\times$ faster than recent state-of-the-art video models, while demonstrating strong generalization to unseen clinical centers on PolypGen.

Our key contributions are as follows:
\begin{itemize}
 \item We propose \model{}, a novel causal streaming framework for video polyp segmentation that requires no initial mask and reformulates lesion segmentation around explicit spatial and temporal background comparisons rather than isolated feature extraction.
 \item We introduce a \emph{Spatial Reference} module that standardizes local features against per-image background statistics, coupled with a persistent \emph{Temporal Reference} governed by a \emph{Protected Delta Rule} that transports a fixed-size associative state via local correspondences and constrains memory updates to the background-orthogonal subspace.
 \item In an extensive set of experiments across SUN-SEG, CVC-ClinicDB, PolypGen, and Kvasir-SEG, we show that \model{} sets a new state of the art in segmentation accuracy and cross-center generalization while achieving real-time throughput with constant memory overhead.
\end{itemize}

The remainder of this paper reviews related work in \cref{sec:related}, describes \model{} in \cref{sec:method}, presents experiments in \cref{sec:exp}, and concludes in the final section.

\section{Related Work}
\label{sec:related}

\begin{figure*}[h!]
    \centering
    \includegraphics[width=\textwidth]{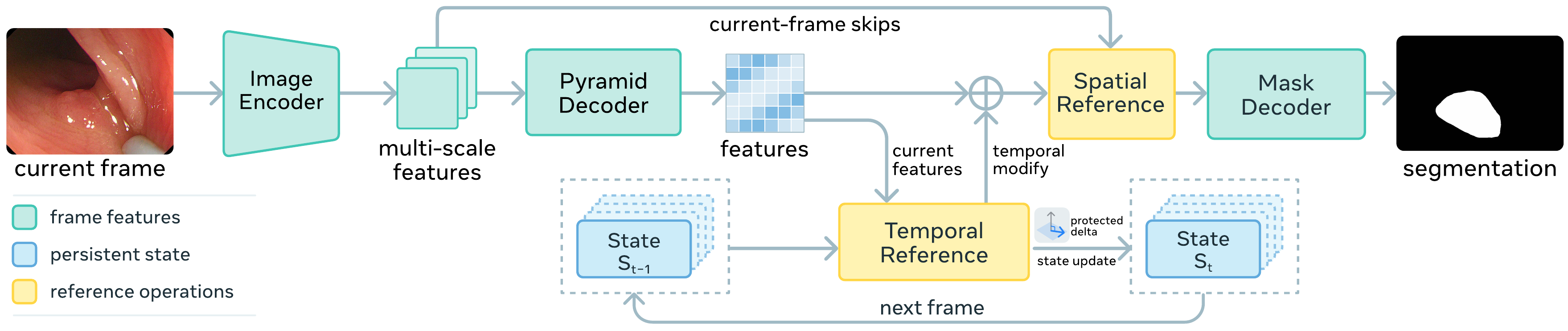}
    \caption{\textbf{\model{} overview.}
    Temporal Reference aligns persistent memory with the current frame and reads a residual correction.
    The Protected Delta Rule constrains memory reads and updates to the subspace orthogonal to the estimated background direction.
    Spatial Reference encodes background-relative appearance for mask prediction, while the updated state passes to the next frame.}
    \label{fig:arch}
\end{figure*}

\paragraph{Polyp Segmentation.}
Polyp segmentation requires distinguishing lesions from visually similar surrounding tissue.
Image-based approaches address this ambiguity through contextual reasoning and reverse-attention refinement~\cite{kim2021uacanet,fan2020pranet,hu2026pranet}, with weakly supervised alternatives reducing the need for dense annotations~\cite{wei2023weakpolyp}.
Video methods extend this reasoning across frames, combining observations through temporal attention, feature alignment, and state-space modeling~\cite{ji2022video,chen2024mast,hu2024sali,chen2025stddnet}.
These designs range from aggregating anchor and neighboring frames to aligning short-term observations and modeling longer temporal dependencies.
Complementary work adapts foundation models through spatio-temporal modules~\cite{fang2024vp} or develops transferable representations for video camouflaged object detection and general video understanding~\cite{pang2024zoomnext, li2024videomamba, cheng2022implicit}.
Together, these approaches study how spatial and temporal evidence can be represented and combined.
We focus on the reference against which that evidence is interpreted.
Parallax describes each location by its standardized departure from predicted background statistics and uses the corresponding background direction to constrain memory reads and updates.
This connects within-frame comparison and cross-frame accumulation through a shared background reference.

\paragraph{Memory-based Video Segmentation.}
Memory-based video segmentation propagates historical information through memory retrieval and recurrent updates. STM~\cite{oh2019video} establishes dense query-to-memory matching. XMem~\cite{cheng2022xmem} introduces a multi-store memory architecture for long-term video segmentation, while Cutie~\cite{cheng2024cutie} incorporates object-level representations to improve memory reading. Recent methods, including SAM~2~\cite{ravi2025sam} and LiVOS~\cite{liu2025livos}, further explore streaming memory and recurrent matching. In parallel, linear attention~\cite{katharopoulos2020transformers} and fast-weight models~\cite{schlag2021linear} establish fixed-size recurrent associative memory, with subsequent advances such as Gated Delta Networks~\cite{yang2025gated} and Gated DeltaNet-2~\cite{hatamizadeh2026gated} introducing adaptive memory erasure and updates. Parallax adapts these ideas to online video polyp segmentation without requiring an initial object mask. Specifically, we maintain a spatially indexed associative state that is transported through learned correspondences together with its accumulated spatial sampling relation. The background reference further constrains memory retrieval and updates, enabling spatially consistent temporal comparisons with memory cost independent of video duration.

\section{Method}
\label{sec:method}

\subsection{Overview}
Parallax builds on an encoder--decoder architecture with persistent memory for streaming video segmentation.
As shown in \cref{fig:arch}, a hierarchical image encoder and pyramid decoder first extract current-frame features and high-resolution skips.
The role of \emph{Spatial Reference} (\cref{sec:sr}) is to express local appearance relative to predicted background statistics, providing a reference for both segmentation and memory access.
\emph{Temporal Reference} (\cref{sec:tr}) then aligns the previous state $S_{t-1}$ with the current frame and reads a residual correction.
Its \emph{Protected Delta Rule} projects read and update directions orthogonal to the estimated background direction and produces the next state $S_t$.
For the final prediction, the shared decoder recomputes Spatial Reference on the corrected features and combines them with current-frame skips.
\Cref{sec:training} describes joint training and streaming inference.

\subsection{Spatial Reference}
\label{sec:sr}

\begin{figure}[t]
    \centering
    \includegraphics[width=\linewidth]{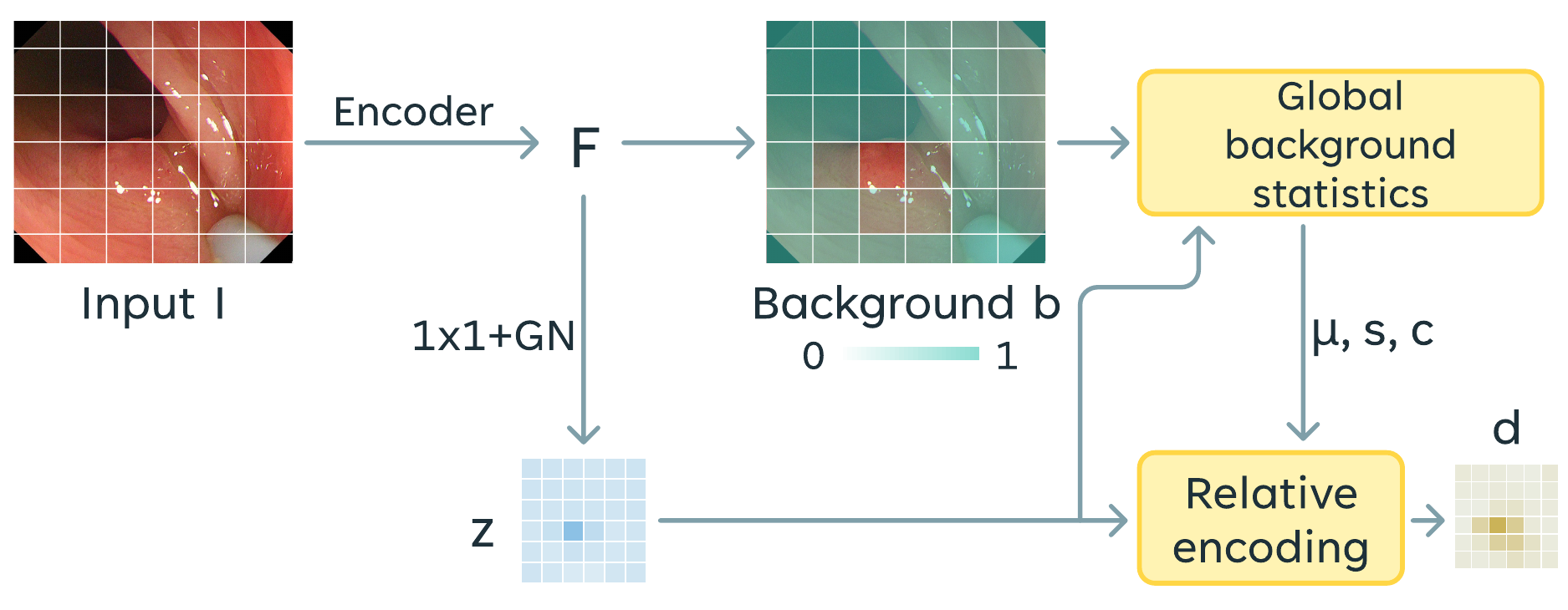}
    \caption{\textbf{Spatial Reference.}
    Predicted background probabilities weight image-wide statistics of $z$.
    The mean $\mu$, standard deviation $s$, and support scalar $c$ define the relative encoding $d$.
    Stronger teal indicates higher background weight.}
    \label{fig:sr}
\end{figure}

Given an input frame $I_t$, a hierarchical image encoder~\cite{ryali2023hiera} and a top-down pyramid decoder produce a feature map $F_t \in \mathbb{R}^{H\times W\times C}$ at one-eighth of the input resolution.
Because a region's appearance is easier to interpret relative to its surrounding tissue than in isolation, we estimate a global background distribution per frame and encode each location's departure from it (Figure~\ref{fig:sr}, omitting $t$ in this subsection).

A pointwise projection followed by group normalization maps $F$ to a compact feature map $z \in \mathbb{R}^{H\times W\times D}$ ($D=32$), while a parallel head predicts per-location background probabilities.
Multiplying these probabilities by the valid-image mask yields nonnegative weights $b(p)$ over the feature grid $\Omega$.
Letting $B = \sum_{p\in\Omega} b(p)$ denote the total background support and $\pi(p) = b(p)/\max(B, \epsilon)$ the normalized weights, we compute the background statistics via
\begin{equation}
\begin{aligned}
    \mu
    &= \sum_{p\in\Omega}\pi(p)\,z(p), \\
    s^2
    &= \max\!\left(
        \sum_{p\in\Omega}\pi(p)\,z(p)^2-\mu^2,
        s_{\min}^2
    \right),
\end{aligned}
\label{eq:background-statistics}
\end{equation}
where $\mu \in \mathbb{R}^D$ is the shared background mean, $s^2 \in \mathbb{R}^D$ is the channel-wise variance, all channel operations are element-wise, and the variance floor $s_{\min}^2 = 0.05$ limits amplification in low-variance channels.

Each location $p$ is then encoded by its standardized departure from the background:
\begin{equation}
\begin{aligned}
    d(p)
    &= c\,\operatorname{clip}\!\left(
        \frac{z(p)-\mu}{s},-\kappa,\kappa
    \right), \\
    c
    &= \frac{B}{B+\gamma N+\epsilon},
\end{aligned}
\label{eq:relative-encoding}
\end{equation}
where $d(p) \in \mathbb{R}^D$ is the relative appearance encoding, $s$ is the channel-wise standard deviation, $N$ is the valid area of the feature grid, $c \in [0, 1)$ is a support scalar that attenuates responses when background support $B$ is scarce, $\operatorname{clip}(x,a,b)$ clamps each component of $x$ to $[a,b]$ to limit the influence of extreme standardized deviations, and $\kappa=5$, $\gamma=0.05$, and $\epsilon=10^{-4}$ are fixed constants.
To refine the framewise prediction, a small convolutional head takes $F$, $d$, $c$, and the coarse foreground probability to predict a logit residual added to the coarse segmentation.
The background head is supervised during training and supplies the reference automatically at inference.

\subsection{Temporal Reference}
\label{sec:tr}

Temporal Reference propagates background-relative representations across time using a spatially indexed associative matrix state $S_t(p) \in \mathbb{R}^{d_k\times d_v}$ across $h=4$ heads ($d_k=8$, $d_v=24$).
As summarized in \cref{alg:temporal_reference}, each frame aligns the previous state to current coordinates, reads a temporal correction prior to mask prediction, and updates the memory afterward.

\begin{algorithm}[t]
\caption{Temporal Reference.}
\label{alg:temporal_reference}
\algrenewcommand{\algorithmiccomment}[1]{\hfill\textcolor{gray}{\scriptsize$\triangleright$ #1}}
\begin{algorithmic}[1]
\footnotesize
\Require Video frames $\{I_t\}_{t=1}^T$, Spatial Reference module, and $\operatorname{MaskDecoder}$.
\State $S_0 \leftarrow \mathbf{0},\ \mathcal{Y} \leftarrow \emptyset$ \Comment{Initialize \textit{Memory State} and \textit{Predictions}}
\For{$t = 1$ \textbf{to} $T$}
    \State $F_t,\, d_t,\, (\mu_t, s_t) \leftarrow \operatorname{SpatialRef}(I_t)$ \Comment{Extract \textit{Features} and \textit{Background Stats}}
    \State $(M_t, \rho_t) \leftarrow \operatorname{Transport}(S_{t-1}, F_t, F_{t-1})$ \Comment{Warp and decay state (Eq.~\ref{eq:state-transport})}
    \State $\pcol{P_t} \leftarrow I - n_t n_t^\top$ \Comment{Build \textit{Background Projector} (Eq.~\ref{eq:background-projector})}
    \State $\pcol{q_t},\, \pcol{k_t},\, v_t \leftarrow \operatorname{Project}(d_t, \pcol{P_t})$ \Comment{Project \textit{Orthogonal Queries \& Keys} (Eq.~\ref{eq:reference-projection})}
    \State $\Delta F_t \leftarrow \operatorname{Read}(M_t, \pcol{q_t}, \rho_t, F_t)$ \Comment{Read \textit{Temporal Correction} (Eq.~\ref{eq:memory-read})}
    \State $\hat{y}_t \leftarrow \operatorname{MaskDecoder}(F_t + \Delta F_t)$ \Comment{Predict \textit{Segmentation Mask}}
    \State $S_t \leftarrow \operatorname{ProtectedWrite}(M_t, \pcol{k_t}, v_t, \pcol{P_t}, F_t)$ \Comment{Update via \textit{Protected Delta} (Eq.~\ref{eq:protected-delta})}
    \State $\mathcal{Y} \leftarrow \mathcal{Y} \cup \{\hat{y}_t\}$ \Comment{Append frame prediction}
\EndFor
\State \Return $\mathcal{Y}$
\end{algorithmic}
\end{algorithm}

To compensate for motion, learned coarse-to-fine correspondences search a $7\times 7$ window and select up to four source locations $\mathcal{N}_t(p)$ with nonnegative weights $a_t(p,j)$, plus a null option for unmatched regions so that the accepted matching mass satisfies $\rho_t(p) = \sum_{j\in\mathcal{N}_t(p)} a_t(p,j) \leq 1$.
We transport and decay the previous state via
\begin{equation}
\begin{aligned}
    \bar S_t(p)
    &= \sum_{j\in\mathcal{N}_t(p)}
       a_t(p,j)S_{t-1}(j),\\
    M_t(p)
    &= \operatorname{Diag}(\alpha_t(p))\bar S_t(p),
\end{aligned}
\label{eq:state-transport}
\end{equation}
where $\bar S_t(p)$ is the warped state, $M_t(p)$ is the decayed state, $\operatorname{Diag}(\cdot)$ forms a diagonal matrix, and $\alpha_t = \exp(-\Delta t\,\tau_t) \in (0,1)^{d_k}$ applies key-channel decay governed by the frame interval $\Delta t$ and a positive rate $\tau_t > 0$ predicted from $F_t$ (omitting spatial indices $p$ below).

Next, we exclude the current background direction from key-space memory interactions.
Projecting the standardized background mean $\bar{\mu}_t = \mu_t / s_t$ defines a unit background direction $n_t \in \mathbb{R}^{d_k}$ and its orthogonal projector $\pcol{P_t}$ (highlighted in \textcolor{gdnblue}{blue}):
\begin{equation}
\begin{aligned}
    n_t
    &= \frac{W_k\bar\mu_t}{\|W_k\bar\mu_t\|_2},\\
    \pcol{P_t}
    &= \pcol{I-n_tn_t^\top},
\end{aligned}
\label{eq:background-projector}
\end{equation}
where $W_k \in \mathbb{R}^{d_k\times D}$ is the learned key projection, $I$ is the $d_k\times d_k$ identity matrix, and $n_t = 0$ when $W_k\bar{\mu}_t = 0$.
Applying $\pcol{P_t}$ to bias-free linear projections yields background-orthogonal queries and keys alongside unconstrained values:
\begin{equation}
\begin{aligned}
    \pcol{q_t}
    &= \nu(\pcol{P_t}W_qd_t),\\
    \pcol{k_t}
    &= \nu(\pcol{P_t}W_kd_t),\\
    v_t &= W_vd_t,
\end{aligned}
\label{eq:reference-projection}
\end{equation}
where $\pcol{q_t}, \pcol{k_t} \in \mathbb{R}^{d_k}$ and $v_t \in \mathbb{R}^{d_v}$ are the query, key, and value vectors, $W_q \in \mathbb{R}^{d_k\times D}$ and $W_v \in \mathbb{R}^{d_v\times D}$ are bias-free projections, and $\nu(x) = x / \sqrt{\|x\|_2^2 + \varepsilon_q^2}$ ($\varepsilon_q = 0.25$) stabilizes vector norms.

Before updating memory, the current query reads from $M_t$:
\begin{equation}
\begin{aligned}
    r_t
    &= M_t^\top\pcol{q_t},\\
    \tilde r_t
    &= \rho_t\,\operatorname{SiLU}(o_t)
       \odot\operatorname{RMSNorm}(r_t),
\end{aligned}
\label{eq:memory-read}
\end{equation}
where $r_t \in \mathbb{R}^{d_v}$ is the raw readout, $\tilde r_t \in \mathbb{R}^{d_v}$ is the gated readout, $\odot$ denotes element-wise multiplication, $o_t \in \mathbb{R}^{d_v}$ is a learned gate from $F_t$, $\rho_t$ suppresses uncertain spatial matches, and affine-free $\operatorname{RMSNorm}$ ($\varepsilon_r = 10^{-4}$) normalizes value channels.
Concatenating all heads and projecting through a zero-initialized matrix $W_o$ gives $\Delta F_t$, preserving the spatial prediction at initialization.
The shared mask decoder combines $F_t + \Delta F_t$ with current-frame skips to predict $\hat{y}_t$.

\paragraph{Protected Delta Rule.}
Extending Gated DeltaNet-2~\cite{hatamizadeh2026gated}, we update memory using erase gates $\beta_t \in (0,1)^{d_k}$ and write gates $w_t \in (0,1)^{d_v}$ predicted from $F_t$.
Because element-wise gating $\beta_t \odot \pcol{k_t}$ can reintroduce a background component, we reproject the erase direction through $\pcol{P_t}$:
\begin{equation}
\begin{aligned}
    \pcol{j_t}
    &= \pcol{P_t}(\beta_t\odot\pcol{k_t}),\\
    e_t
    &= w_t\odot v_t-M_t^\top\pcol{j_t},\\
    S_t
    &= M_t+\pcol{k_t}e_t^\top,
\end{aligned}
\label{eq:protected-delta}
\end{equation}
where $\pcol{j_t} \in \mathbb{R}^{d_k}$ is the background-orthogonal erase direction, $e_t \in \mathbb{R}^{d_v}$ is the residual error, and $S_t \in \mathbb{R}^{d_k\times d_v}$ is the updated state.
Equivalently,
\begin{equation}
\begin{aligned}
    S_t
    &= (I-\pcol{k_t}\pcol{j_t}^\top)M_t\\
    &\quad+\pcol{k_t}(w_t\odot v_t)^\top,
\end{aligned}
\label{eq:delta-operator}
\end{equation}
which decouples selective erasure along $\pcol{j_t}$ from value writing along $\pcol{k_t}$.

\paragraph{Background invariance.}
Since $n_t^\top \pcol{k_t} = 0$, additive writes preserve the state's response along the current background direction:
\begin{equation}
    n_t^\top(S_t-M_t)=0.
\label{eq:background-preservation}
\end{equation}
Likewise, $n_t^\top \pcol{j_t} = 0$ and $n_t^\top \pcol{q_t} = 0$ guarantee that any background-aligned perturbation $n_t a^\top$ ($a \in \mathbb{R}^{d_v}$) affects neither retrieval nor erasure:
\begin{equation}
\begin{aligned}
    (M_t+n_ta^\top)^\top\pcol{q_t}
    &=M_t^\top\pcol{q_t},\\
    (M_t+n_ta^\top)^\top\pcol{j_t}
    &=M_t^\top\pcol{j_t}.
\end{aligned}
\label{eq:erase-protection}
\end{equation}
When $d_t = 0$, the bias-free projections yield $\pcol{q_t} = \pcol{k_t} = v_t = 0$, giving zero readout and update.

\subsection{Training and Inference}
\label{sec:training}

We jointly optimize the image encoder with the segmentation, correspondence, and memory modules.
Video masks are supervised with boundary-weighted binary cross-entropy (BCE) and soft Dice loss ($\mathcal{L}_{\mathrm{video}}$).
The spatial loss $\mathcal{L}_{\mathrm{spatial}}$ sums separately averaged losses on query frames and independently sampled training images.
Each combines refined, coarse, and scale-averaged intermediate predictions with weights $1$, $0.5$, and $0.5$, together with background BCE weighted by $\lambda_{\mathrm{bg}}$ against the area-resized background mask.

We additionally apply focused BCE ($\mathcal{L}_{\mathrm{focus}}$) to the final video predictions at selected valid pixels.
Selection prioritizes spatial prediction errors, ground-truth boundaries, and uncertain spatial predictions, then fills the remaining budget with random valid pixels.
Spatial predictions are detached during selection, and BCE is averaged over selected pixels within each frame and then across supervised frames.

We supervise coarse and fine correspondence distributions using detached encoder features.
Real frame pairs use bidirectional cross-entropy with DIS correspondences~\cite{kroeger2016dis}, filtered by valid-image support and forward--backward consistency ($\mathcal{L}_{\mathrm{real}}$).
Synthetic pairs use affine transformations and inserted occlusions, assigning occluded and out-of-view locations to the null option ($\mathcal{L}_{\mathrm{synthetic}}$).
Fine sampling weights also receive video segmentation gradients.
The overall objective is
\begin{equation}
\begin{aligned}
    \mathcal{L}
    &= \mathcal{L}_{\mathrm{video}}
       + \mathcal{L}_{\mathrm{spatial}}
       + \lambda_{\mathrm{focus}}\mathcal{L}_{\mathrm{focus}} \\
    &\quad + \lambda_{\mathrm{real}}\mathcal{L}_{\mathrm{real}}
       + \lambda_{\mathrm{synthetic}}\mathcal{L}_{\mathrm{synthetic}},
\end{aligned}
\label{eq:training-objective}
\end{equation}
where $\lambda_{\mathrm{bg}}$, $\lambda_{\mathrm{focus}}$,
$\lambda_{\mathrm{real}}$, and $\lambda_{\mathrm{synthetic}}$
are loss-weight hyperparameters.

\paragraph{Training schedule and streaming inference.}
Each training episode supervises 16 frames after replaying 8 context frames (also sampling 0 or 32) without gradients to populate the recurrent state; image encoding is batched across frames while memory updates run sequentially.
At inference, we initialize $S_0 = \mathbf{0}$ at each video boundary so the first frame uses the spatial prediction to populate memory without an initial mask.
Subsequent frames run causally, requiring constant $O(HW\,h\,d_kd_v)$ state storage independent of video length and at most four neighbor accesses per location.

\begin{table*}[t]
\centering
\footnotesize
\setlength{\tabcolsep}{3pt}
\renewcommand{\arraystretch}{1.15}

\begin{tabularx}{\textwidth}{l*{16}{>{\centering\arraybackslash}X}}
  & \multicolumn{4}{c}{\textbf{SUN-SEG-Easy}}
  & \multicolumn{4}{c}{\textbf{SUN-SEG-Hard}}
  & \multicolumn{4}{c}{\textbf{CVC-ClinicDB}}
  & \multicolumn{4}{c}{\textbf{PolypGen}} \\

  \cmidrule(lr){2-5}
  \cmidrule(lr){6-9}
  \cmidrule(lr){10-13}
  \cmidrule(lr){14-17}

  Method
  & $S_{\alpha}$ & $E_{\phi}^{mn}$ & $F_{\beta}^{w}$ & Dice
  & $S_{\alpha}$ & $E_{\phi}^{mn}$ & $F_{\beta}^{w}$ & Dice
  & $S_{\alpha}$ & $E_{\phi}^{mn}$ & $F_{\beta}^{w}$ & Dice
  & $S_{\alpha}$ & $E_{\phi}^{mn}$ & $F_{\beta}^{w}$ & Dice \\

  \noalign{\hrule height 1pt}

  \nvsdot\,ZoomNeXt \citep{pang2024zoomnext}
  & 84.80 & 85.95 & 77.05 & 77.73
  & 85.27 & 86.72 & 76.89 & 78.03
  & 90.13 & 94.96 & 86.68 & 89.35
  & \mainSecondCell{81.64} & 78.57 & 44.08 & \mainSecondCell{68.72} \\

  \nvsdot\,SLT-Net \citep{cheng2022implicit}
  & 87.34 & 91.45 & 81.40 & 82.92
  & 87.79 & \mainThirdCell{92.74} & 80.88 & 83.48
  & 88.14 & 94.73 & 84.62 & 87.29
  & 79.98 & 78.31 & 41.77 & 65.97 \\

  \nvsdot\,VideoMamba \citep{li2024videomamba}
  & 82.95 & 85.73 & 59.99 & 76.53
  & 81.73 & 85.83 & 57.06 & 75.43
  & 80.46 & 80.27 & 54.36 & 76.51
  & 69.99 & 64.33 & 18.03 & 44.64 \\

  \hline

  \ipsdot\,WeakPolyp \citep{wei2023weakpolyp}
  & 89.03 & 92.27 & 82.26 & 84.68
  & 88.74 & 92.27 & 80.94 & 83.92
  & 89.81 & 94.59 & 85.23 & 87.86
  & 64.54 & 58.68 & 15.50 & 34.17 \\

  \ipsdot\,PraNet \citep{fan2020pranet}
  & 87.60 & 91.41 & 80.35 & 82.59
  & 88.21 & 92.12 & 80.49 & 83.48
  & 90.45 & 94.29 & 84.31 & 89.14
  & 79.33 & 77.43 & 41.41 & 66.38 \\

  \ipsdot\,PraNetV2 \citep{hu2026pranet}
  & 87.33 & 90.01 & 80.09 & 81.72
  & 87.04 & 90.32 & 79.24 & 81.51
  & 82.20 & 86.98 & 59.39 & 83.60
  & 79.08 & 77.78 & 40.46 & 65.21 \\

  \ipsdot\,VP-SAM \citep{fang2024vp}
  & 80.03 & 83.31 & 68.33 & 70.05
  & 78.48 & 82.31 & 65.20 & 67.29
  & 74.09 & 79.74 & 55.92 & 61.01
  & 59.42 & 45.54 &  1.89 & 26.06 \\

  \hline

  \vpsdot\,PNS+ \citep{ji2022video}
  & 83.10 & 82.20 & 71.04 & 73.79
  & 82.23 & 81.90 & 68.68 & 72.38
  & 60.62 & 57.76 & 21.68 & 76.63
  & 72.23 & 64.02 & 20.51 & 54.76 \\

  \vpsdot\,MAST \citep{chen2024mast}
  & 85.59 & 89.54 & 78.79 & 80.08
  & 86.29 & 91.36 & 78.78 & 80.87
  & 90.11 & 95.27 & 85.80 & 88.66
  & \mainThirdCell{81.57} & \mainBestCell{\textbf{83.78}} & \mainSecondCell{46.24} & 65.48 \\

  \vpsdot\,SALI \citep{hu2024sali}
  & 85.99 & 90.09 & 78.55 & 80.40
  & 86.65 & 91.05 & 78.44 & 81.26
  & \mainThirdCell{91.60} & \mainThirdCell{96.45} & \mainThirdCell{88.15} & \mainThirdCell{91.21}
  & 80.97 & \mainSecondCell{82.42} & \mainThirdCell{45.58} & \mainThirdCell{67.45} \\

  \vpsdot\,STDDNet \citep{chen2025stddnet}
  & \mainThirdCell{89.84$^{\dagger}$} & \mainBestCell{\textbf{93.43}$^{\dagger}$} & \mainBestCell{\textbf{85.08}$^{\dagger}$} & \mainSecondCell{85.86$^{\dagger}$}
  & \mainThirdCell{88.75$^{\dagger}$} & 92.66$^{\dagger}$ & \mainThirdCell{83.32$^{\dagger}$} & \mainThirdCell{84.59$^{\dagger}$}
  & 88.60 & 92.83 & 77.93 & 87.12
  & 74.54 & 72.55 & 32.74 & 53.81 \\

  \hline

  \rowcolor[gray]{.95}
  \ipsdot\,\textbf{\model{} \singleframe}
  & \mainSecondCell{90.01} & \mainThirdCell{92.36} & \mainSecondCell{83.91} & \mainThirdCell{85.76}
  & \mainSecondCell{90.74} & \mainBestCell{\textbf{93.57}} & \mainBestCell{\textbf{84.48}} & \mainSecondCell{86.91}
  & \mainSecondCell{93.01} & \mainBestCell{\textbf{96.61}} & \mainSecondCell{91.08} & \mainSecondCell{92.53}
  & 79.45 & 76.06 & 40.19 & 64.63 \\

  \rowcolor[gray]{.95}
  \vpsdot\,\textbf{\model{}}
  & \mainBestCell{\textbf{91.01}} & \mainSecondCell{92.42} & \mainThirdCell{83.70} & \mainBestCell{\textbf{86.82}}
  & \mainBestCell{\textbf{91.79}} & \mainSecondCell{93.48} & \mainSecondCell{83.99} & \mainBestCell{\textbf{88.06}}
  & \mainBestCell{\textbf{93.07}} & \mainSecondCell{96.57} & \mainBestCell{\textbf{91.10}} & \mainBestCell{\textbf{92.55}}
  & \mainBestCell{\textbf{82.78}} & \mainThirdCell{81.63} & \mainBestCell{\textbf{46.55}} & \mainBestCell{\textbf{70.30}} \\

\end{tabularx}
\caption{\textbf{SUN-SEG, CVC-ClinicDB, and PolypGen} segmentation results.
Method categories are indicated by \nvsdot\,NVS, \ipsdot\,IPS, and \vpsdot\,VPS.
$^{\dagger}$ results are from the original paper~\cite{chen2025stddnet}.}
\label{tab:main}
\end{table*}

\section{Experiments}
\label{sec:exp}

This section compares our method to state-of-the-art approaches across multiple benchmarks to show its effectiveness.
We evaluate \model{} on video polyp segmentation using SUN-SEG~\citep{ji2022video}, CVC-ClinicDB~\citep{bernal2015wm}, and PolypGen~\citep{ali2023multi}, and further evaluate our single-frame spatial model on Kvasir-SEG~\citep{jha2019kvasir}.
We begin with quantitative comparisons and runtime profiling in \cref{sec:main-results}, followed by component ablations in \cref{sec:ablations}, resource scaling in \cref{sec:resource-scaling}, and qualitative results in \cref{sec:qualitative}.

\paragraph{Datasets.}
On \textbf{SUN-SEG}~\citep{ji2022video}, the training set contains 19,544 frames from 112 colonoscopy clips, while evaluation is split into 17,070 Easy frames and 12,522 Hard frames across Seen and Unseen subsets.
On \textbf{CVC-ClinicDB}~\citep{bernal2015wm}, we randomly split the 612 annotated frames (29 disjoint sequences, IDs \texttt{0--28}) into 367 training (17 sequences), 122 validation (IDs \texttt{1, 8, 9, 15, 21, 24}), and 123 test frames (IDs \texttt{3, 4, 6, 18, 22, 23}).
On \textbf{PolypGen}~\citep{ali2023multi}, we train on 4,313 frames from 15 polyp-containing and 13 negative-only sequences across centers C1--C5, and evaluate the full model on 432 frames from eight polyp-containing sequences at the unseen center C6.
Finally, \textbf{Kvasir-SEG}~\citep{jha2019kvasir} consists of 1,000 independent still polyp images without temporal context; following the standard 900/100 training and test partition from PraNet~\citep{fan2020pranet}, we further divide the 900 training images into 810 training and 90 validation images.

\paragraph{Implementation details.}
We describe the SUN-SEG configuration below; settings for the other datasets are provided in Appendix~\ref{sec:supp-reproducibility}. By default, \model{} uses a Hiera-Base+~\citep{ryali2023hiera} encoder initialized from SAM~2.1, a 96-channel pyramid decoder, and four memory heads with key and value dimensions of 8 and 24, respectively.
The task-specific layers are initialized independently and trained jointly with the encoder.
We use AdamW with peak learning rates of $5\times10^{-6}$ for the encoder and $10^{-4}$ for the remaining layers, setting $\lambda_{\mathrm{bg}}=\lambda_{\mathrm{focus}}=\lambda_{\mathrm{real}}=0.1$
and $\lambda_{\mathrm{synthetic}}=0.05$.
Weight decay is $10^{-2}$ for the spatial network and $10^{-4}$ for the temporal modules.
We use 100 warm-up updates followed by cosine decay schedule.
Each update accumulates two batches of three video episodes.
An episode contains 16 supervised frames, sampled at stride 1 or 2, with up to 32 preceding frames used to initialize the memory.
We additionally sample four independent images per episode for spatial supervision.
Inputs are resized with their aspect ratios preserved and padded to $448\times448$.
Augmentations include random crops, flips, rotations, color jitter, gamma adjustment, and Gaussian blur, with shared geometric transforms across each episode.
Training uses one RTX~5090, bfloat16 mixed precision and group-wise gradient norm clipping at 1.0.
At inference, we use FP32, process frames sequentially, and reset the state at video boundaries.

\paragraph{Metrics.}
We report structure measure ($S_{\alpha}$), mean enhanced-alignment measure ($E_{\phi}^{mn}$), weighted F-measure ($F_{\beta}^{w}$), and Dice as percentages.

\subsection{Main Results}
\label{sec:main-results}

\paragraph{Video polyp segmentation.}
\cref{tab:main} compares \model{} with natural video segmentation (NVS), image polyp segmentation (IPS), and video polyp segmentation (VPS) baselines. The full model achieves the highest Dice and $S_{\alpha}$ across the three benchmarks among the compared methods.
On SUN-SEG, it reaches 86.82\% Dice on Easy and 88.06\% on Hard, exceeding WeakPolyp by 2.14 and 4.14 percentage points, respectively. The single-frame variant (\model{}\singleframe) surpasses all listed IPS and VPS baselines across all four metrics on Hard. Both variants outperform the listed baselines in Dice across the four SUN-SEG subsets (\cref{tab:sunseg-subsets}).

On CVC-ClinicDB, the full and single-frame variants surpass SALI across all four metrics, with Dice scores of 92.55\% and 92.53\%, respectively.

We further assess cross-center generalization on PolypGen. \model{} trained on C1--C5 reaches 70.30\% Dice on held-out center C6, exceeding ZoomNeXt, SALI, and its single-frame variant by 1.58, 2.85, and 5.67 percentage points, respectively. It also leads the compared methods in $S_{\alpha}$ (82.78\%) and $F_{\beta}^{w}$ (46.55\%).
\begin{table}[t]
\centering
\scriptsize
\setlength{\tabcolsep}{3pt}
\renewcommand{\arraystretch}{1.15}

\begin{tabularx}{\linewidth}{l*{4}{>{\centering\arraybackslash}X}}
  & \multicolumn{2}{c}{\textbf{SUN-SEG-Easy}}
  & \multicolumn{2}{c}{\textbf{SUN-SEG-Hard}} \\
  \cmidrule(lr){2-3}
  \cmidrule(lr){4-5}
  Method & Seen & Unseen & Seen & Unseen \\
  \noalign{\hrule height 1pt}

  \ipsdot\,WeakPolyp \citep{wei2023weakpolyp}
  & 91.72 & 81.99 & 88.12 & 82.03 \\

  \vpsdot\,SALI \citep{hu2024sali}
  & 91.44 & 76.18 & 86.03 & 79.13 \\

  \vpsdot\,STDDNet \citep{chen2025stddnet}
  & 91.80$^{\dagger}$ & 79.91$^{\dagger}$
  & 88.35$^{\dagger}$ & 80.82$^{\dagger}$ \\

  \hline

  \rowcolor[gray]{.95}
  \ipsdot\,\textbf{\model{} \singleframe}
  & \mainSecondCell{92.44} & \mainSecondCell{83.20}
  & \mainSecondCell{91.18} & \mainSecondCell{84.99} \\

  \rowcolor[gray]{.95}
  \vpsdot\,\textbf{\model{}}
  & \mainBestCell{\textbf{92.99}}
  & \mainBestCell{\textbf{84.47}}
  & \mainBestCell{\textbf{91.68}}
  & \mainBestCell{\textbf{86.44}} \\

\end{tabularx}
\caption{\textbf{SUN-SEG subset comparison.}
Dice (\%) on seen and unseen subsets.
$^{\dagger}$ denotes results from original paper~\cite{chen2025stddnet}}
\label{tab:sunseg-subsets}
\end{table}

\paragraph{Single-frame segmentation.}
Because Kvasir-SEG contains static, unordered images without temporal information, we evaluate our single-frame variant (\model{} \singleframe) on this benchmark.
Despite not using recurrent temporal memory, \cref{tab:kvasir} shows that \model{} \singleframe achieves the highest accuracy among all baselines across every metric, reaching 91.49\% Dice (+0.52 points over WeakPolyp) and 92.65\% $S_{\alpha}$.

\begin{table}[t]
\centering
\footnotesize
\setlength{\tabcolsep}{3pt}
\renewcommand{\arraystretch}{1.15}

\begin{tabularx}{\linewidth}{l*{4}{>{\centering\arraybackslash}X}}
  Method & $S_{\alpha}$ & $E_{\phi}^{mn}$ & $F_{\beta}^{w}$ & Dice \\
  \noalign{\hrule height 1pt}

  ZoomNeXt \citep{pang2024zoomnext} & 87.47 & 90.27 & 78.86 & 85.03 \\
  PraNet \citep{fan2020pranet} & 88.87 & 91.28 & 81.59 & 86.15 \\
  PraNetV2 \citep{hu2026pranet} & \mainThirdCell{89.37} & \mainThirdCell{91.83} & \mainThirdCell{84.53} & \mainThirdCell{86.95} \\
  Polyp-PVT \citep{dong2021polyp} & 87.40 & 90.26 & 81.21 & 84.52 \\
  G-CASCADE \citep{rahman2024g} & 88.35 & 91.63 & 83.78 & 85.95 \\
  WeakPolyp \citep{wei2023weakpolyp} & \mainSecondCell{91.73} & \mainSecondCell{94.60} & \mainSecondCell{88.64} & \mainSecondCell{90.97} \\

  \hline

  \rowcolor[gray]{.95}
  \textbf{\model{} \singleframe}
  & \mainBestCell{\textbf{92.65}} & \mainBestCell{\textbf{94.78}} & \mainBestCell{\textbf{89.65}} & \mainBestCell{\textbf{91.49}} \\

\end{tabularx}
\caption{\textbf{Kvasir-SEG} segmentation results.}
\label{tab:kvasir}
\end{table}

\paragraph{Inference efficiency.}
\cref{tab:efficiency} reports throughput on an RTX 5090 at batch size 1.
With Hiera-Base+ (70.33M parameters) on consecutive $448\times448$ frames, \model{} operates at 85.50 image/s, which is 5.3$\times$ faster than SLT-Net (16.27 image/s) and 3.8$\times$ faster than SALI (22.37 image/s).
Swapping to a PVTv2-B2 backbone at the same resolution reaches 90.77 image/s with 26.49M parameters, outperforming all compared baselines in speed.

\begin{table}[t]
\centering
\footnotesize
\setlength{\tabcolsep}{4pt}
\renewcommand{\arraystretch}{1.15}

\begin{tabularx}{\linewidth}{ll*{2}{>{\centering\arraybackslash}X}}
  method & backbone & \#param & image/s \\
  \noalign{\hrule height 1pt}
  SLT-Net \citep{cheng2022implicit}  & PVTv2-B5   & 164.69M & 16.27 \\
  ZoomNeXt \citep{pang2024zoomnext} & PVTv2-B2   &  28.18M & 43.90 \\
  PNS+ \citep{ji2022video}          & Res2Net-50 &  26.87M & 67.79 \\
  MAST \citep{chen2024mast}         & PVTv2-B2   &  26.20M & 56.74 \\
  SALI \citep{hu2024sali}           & PVTv2-B5   &  82.76M & 22.37 \\
  VP-SAM \citep{fang2024vp}         & ViT-B      & 145.50M & 44.48 \\
  STDDNet \citep{chen2025stddnet}   & PVTv2-B2   &  29.67M & 47.21 \\
  \hline
  \rowcolor[gray]{.95}
  \textbf{\model{}} & PVTv2-B2 & 26.49M & \mainBestCell{\textbf{90.77}} \\
  \rowcolor[gray]{.95}
  \textbf{\model{}} & Hiera-Base+ & 70.33M & \mainSecondCell{85.50} \\
\end{tabularx}
\caption{\textbf{Efficiency comparison} on an RTX 5090.}
\label{tab:efficiency}
\end{table}

\subsection{Ablation Studies}
\label{sec:ablations}

We conduct ablation studies on SUN-SEG to validate our architectural components, backbone selection, supervision objectives, and history horizon.

\begin{table}[t]
\centering
\footnotesize
\setlength{\tabcolsep}{5pt}
\renewcommand{\arraystretch}{1.12}
\newcommand{\rmgray}{\cellcolor[gray]{.90}}

\begin{tabular}{@{}l@{\hspace{10pt}}c@{\hspace{10pt}}c@{\hspace{10pt}}c@{}}
  & {SUN-SEG-Hard} & & {Throughput} \\
  Setting & Dice & & image/s \\
  \noalign{\hrule height 0.9pt}
  \textbf{Hiera-Base+} {\scriptsize Baseline}
  & 82.67 & & \textbf{116.4} \\
  \hspace{0.4em}a. \textbf{add} {\scriptsize Spatial Reference}
  & 86.91 & & 104.8 \\
  \hspace{0.4em}b. \textbf{add} {\scriptsize Temporal Reference (GDN2)}
  & 87.27 & & 86.8 \\
  \rowcolor[gray]{.90}
  \hspace{0.4em}c. \textbf{replace} {\scriptsize GDN2}
  \textbf{with} {\scriptsize Protected Delta}
  & \textbf{88.06} & & 85.5 \\
\end{tabular}

\caption{\textbf{Building Parallax.} Starting from a plain framewise encoder--decoder baseline, progressively adding Spatial Reference, Temporal Reference, and the Protected Delta rule steadily improves accuracy with minimal runtime overhead. We report Dice (\%) on SUN-SEG-Hard and FP32 inference speed (image/s) on an RTX 5090. Our final model is shaded in \colorbox[gray]{.90}{gray}.}
\label{tab:abl-roadmap}
\end{table}

\paragraph{Component roadmap.}
\cref{tab:abl-roadmap} breaks down the progressive gains from a plain framewise baseline to the full \model{} model on SUN-SEG-Hard.
Adding \emph{Spatial Reference} yields the largest single improvement of +4.24 percentage points (from 82.67\% to 86.91\% Dice) at 104.8\,image/s, confirming the benefit of normalizing local appearance against per-frame background statistics.
Incorporating \emph{Temporal Reference} with standard GDN2 updates lifts Dice to 87.27\%, while replacing GDN2 with our \emph{Protected Delta} rule reaches 88.06\% (+0.79 points) at virtually identical speed (85.5 vs.\ 86.8\,image/s), showing that background-orthogonal protection prevents memory contamination with negligible overhead.

\begin{figure}[t]
    \centering
    \includegraphics[width=\columnwidth]{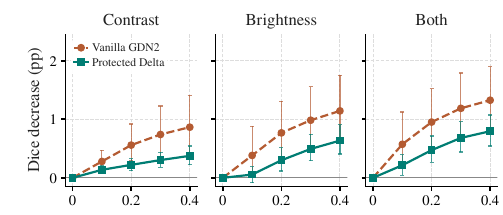}
    \caption{\textbf{Sensitivity to historical background perturbations.}
    The horizontal axis shows perturbation strength $s$.
    Dice decrease is measured relative to clean inputs in percentage points (lower is better).}
    \label{fig:history-bg-perturbation}
\end{figure}

\paragraph{Sensitivity to historical background perturbations.}
We compare Vanilla GDN2 and Protected Delta on the SUN-SEG Hard-Unseen subset.
We perturb the brightness and contrast of background pixels in preceding frames while keeping the current frame unchanged. As shown in \cref{fig:history-bg-perturbation}, \emph{Protected Delta yields a smaller mean Dice drop across all three perturbation types.}
At $s=0.4$, the combined perturbation reduces Dice by 0.80 percentage points with Protected Delta and 1.32 points with Vanilla GDN2.

\paragraph{Training supervision.}
\cref{tab:abl-loss} isolates each auxiliary objective on SUN-SEG-Hard.
Removing explicit background supervision ($\mathcal{L}_{\mathrm{bg}}$) causes the largest drop (-0.94 points, from 88.06\% to 87.12\%), as it weakens both the spatial standardization baseline and the orthogonal background projector.
Disabling both correspondence losses ($\mathcal{L}_{\mathrm{syn}}$ and $\mathcal{L}_{\mathrm{real}}$) lowers Dice to 87.41\% (-0.65 points), whereas retaining either real DIS correspondences (87.68\%) or synthetic occlusion matching (87.73\%) partially recovers accuracy, confirming their complementary roles.

\paragraph{History horizon.}
\cref{tab:abl-history} evaluates test-time truncation of the recurrent state window on SUN-SEG-Hard.
Accuracy scales monotonically with history length from frame-only inference (86.97\% at 0 frames) to 87.32\% at 8 frames and 87.79\% at 16 frames, while a 32-frame window (88.01\%) nearly recovers full-sequence streaming performance (88.06\%).

\paragraph{Backbone choice and transferability.}
\cref{tab:abl-backbone} compares five encoders under the same training schedule.
ResNet-50~\cite{he2016deep} is fastest (141.9\,images/s), with Dice scores of 82.80\% on Easy and 83.24\% on Hard.
Hiera-Small \citep{ryali2023hiera} closely matches PVTv2-B2~\cite{wang2022pvtv2} in Dice at 23\% higher throughput.
Hiera-Base+ \citep{ryali2023hiera} achieves the highest Dice on both subsets at $1.75\times$ the throughput of PVTv2-B5. \emph{Though our PVTv2 variant performs well, for streaming, we favor Hiera-Base+ because it further improves Dice on both subsets and delivers $1.75\times$ the throughput of PVTv2-B5.}

\begin{table*}[t]
\centering
\footnotesize
\setlength{\tabcolsep}{3.5pt}
\renewcommand{\arraystretch}{1.15}

\providecommand{\cmark}{\ding{51}}
\providecommand{\xmark}{\ding{55}}

\captionsetup{aboveskip=5pt, belowskip=0pt}
\captionsetup[subtable]{
  format=plain,
  font=footnotesize,
  labelformat=parens,
  labelsep=space,
  justification=centering,
  singlelinecheck=false,
  skip=3pt
}

\newcommand{\ablpanel}[5]{%
  \begin{subtable}[t]{#1}
    \centering
    \begin{tabular}[t]{#2}
      #3
    \end{tabular}
    \caption{#4}
    \label{#5}
  \end{subtable}%
}

\ablpanel{0.33\textwidth}{cccc}{%
  w.\ $\mathcal{L}_{\mathrm{bg}}$ & w.\ $\mathcal{L}_{\mathrm{syn}}$ & w.\ $\mathcal{L}_{\mathrm{real}}$ & Dice \\
  \noalign{\hrule height 1pt}
  \xmark & \cmark & \cmark & 87.12 \\
  \cmark & \xmark & \xmark & 87.41 \\
  \cmark & \xmark & \cmark & {87.68} \\
  \cmark & \cmark & \xmark & {87.73} \\
  \rowcolor[gray]{.95}
  \cmark & \cmark & \cmark & {\textbf{88.06}} \\
}{%
  \textbf{Training supervision.}
  Role of auxiliary loss terms.
}{tab:abl-loss}%
\hfill
\ablpanel{0.23\textwidth}{lc}{%
  history & Dice \\
  \noalign{\hrule height 1pt}
  0 (image) & 86.97 \\
  8         & 87.32 \\
  16        &{87.79} \\
  32        & {88.01} \\
  \rowcolor[gray]{.95}
  all       & {\textbf{88.06}} \\
}{%
  \textbf{History horizon.}
  Inference window length.
}{tab:abl-history}%
\hfill
\ablpanel{0.40\textwidth}{lccc}{%
  backbone & Easy & Hard & image/s \\
  \noalign{\hrule height 1pt}
  ResNet-50
  & 82.8 & 83.24
  & {\textbf{141.9}} \\
  PVTv2-B2
  & {85.79} & {86.84}
  & {90.8} \\
  PVTv2-B5
  & {86.33} & {86.89}
  & 48.9 \\
  Hiera-Small
  & 85.74 & 86.56
  & {112.1} \\
  \rowcolor[gray]{.95}
  \textbf{Hiera-Base+}
  & {\textbf{86.82}}
  & {\textbf{88.06}}
  & 85.5 \\
}{%
  \textbf{Backbone transfer.}
  Dice and speed on SUN-SEG.
}{tab:abl-backbone}

\caption{\textbf{Ablations on SUN-SEG.} We analyze (a) auxiliary supervision losses on SUN-SEG-Hard, (b) available history length at inference on SUN-SEG-Hard, and (c) transferability across encoder architectures on SUN-SEG-Easy and SUN-SEG-Hard. Default settings are shaded in \colorbox[gray]{.90}{gray.}}
\label{tab:ablations}
\end{table*}

\subsection{Temporal Scaling}
\label{sec:resource-scaling}

\begin{figure}[t]
  \centering
  \captionsetup[subfigure]{font=footnotesize,skip=2pt}
  \subfloat[GPU memory\label{fig:temporal-memory}]{%
    \includegraphics[width=.49\linewidth]{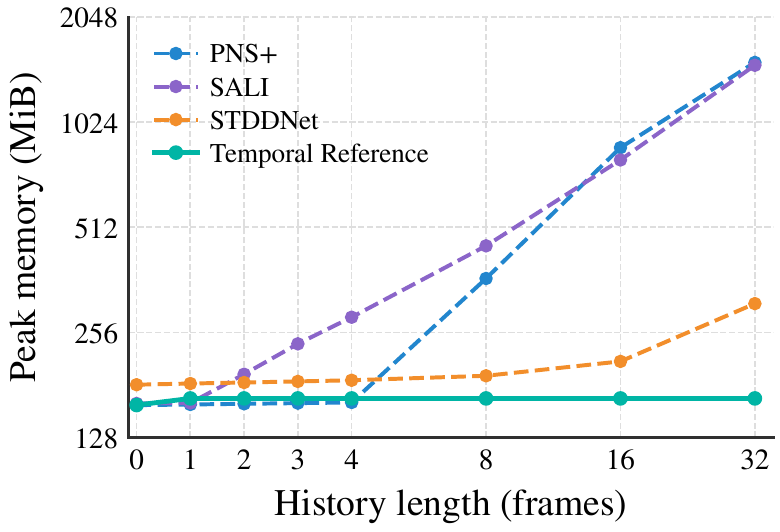}}\hfill
  \subfloat[Inference latency\label{fig:temporal-latency}]{%
    \includegraphics[width=.49\linewidth]{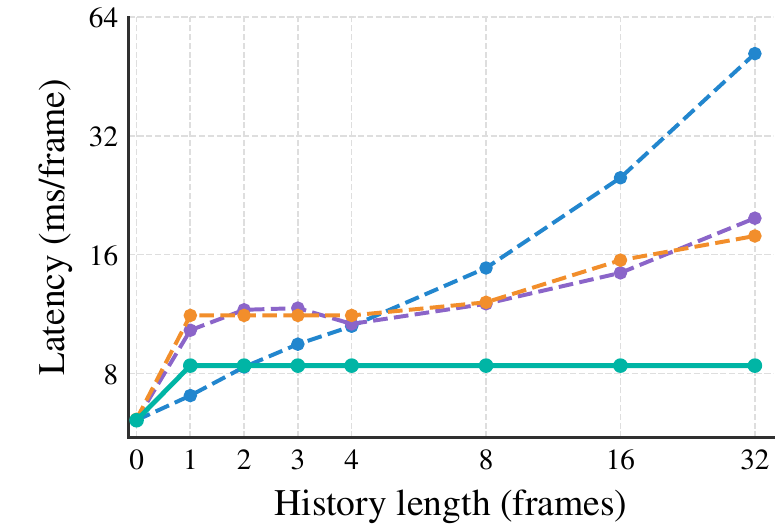}}
  \caption{\textbf{Temporal scaling} using shared PVTv2-B2 encoder.}
  \label{fig:sunseg-scaling}
\end{figure}

We finally evaluate how temporal inference scales with history length.
To ensure a fair comparison, we attach temporal modules from PNS+, SALI and STDDNet, together with our Temporal Reference, to a shared PVTv2-B2 backbone.
All models are profiled on synthetic $352\times352$ inputs at batch size 1 in FP32 on an RTX 5090, measuring the shared encoder and temporal operations while excluding final segmentation heads.
As shown in \cref{fig:sunseg-scaling}, enlarging the temporal window or memory bank steadily increases both memory consumption and latency for prior modules.
In contrast, Temporal Reference maintains a constant peak memory and nearly flat per-frame latency by propagating a fixed-size recurrent state.

\subsection{Qualitative Results}
\label{sec:qualitative}

\begin{figure}[t]
    \centering
    \includegraphics[width=\columnwidth]{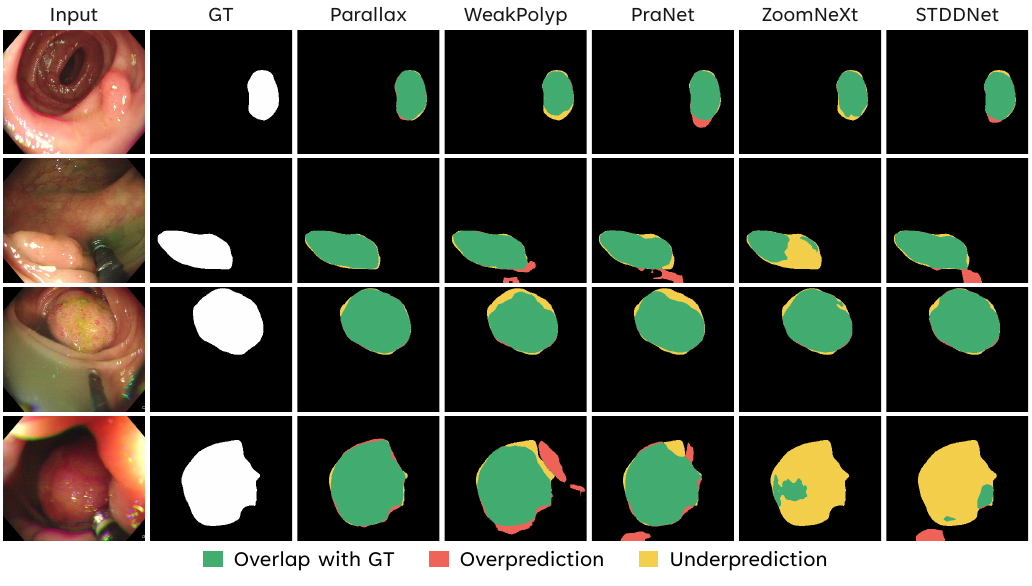}
    \caption{\textbf{Qualitative comparison on SUN-SEG Hard-Unseen.} Green marks correctly segmented polyp pixels; red and yellow mark over- and under-segmentation, respectively.}
    \label{fig:qualitative}
\end{figure}

\paragraph{Mask quality.}We present a qualitative comparison with competing methods on challenging SUN-SEG Hard-Unseen clips in \cref{fig:qualitative}.
While prior IPS and VPS baselines frequently produce false-positive activations on specular mucosal reflections and background folds or lose target boundaries under rapid camera motion, \model{} suppresses background distractors and preserves complete polyp masks across frames.

\begin{figure}[t]
    \centering
    \includegraphics[width=\columnwidth]{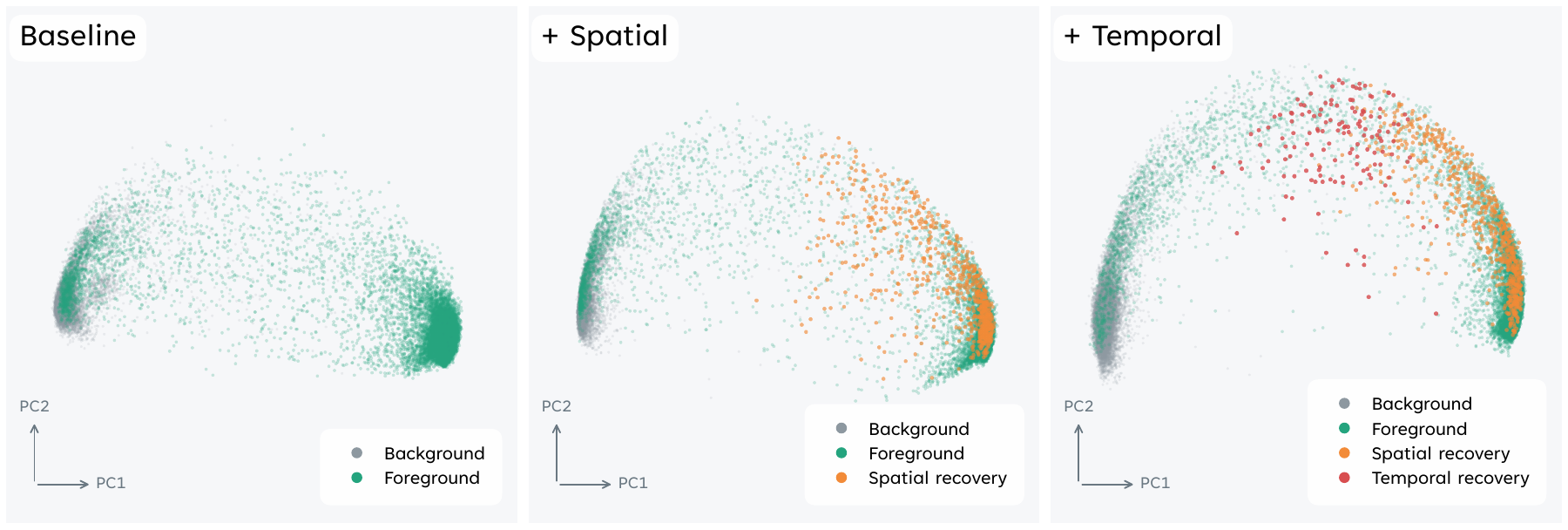}
    \caption{\textbf{Feature separation and foreground recovery.}
    PCA of matched decoder features across SUN-SEG Hard-Unseen.
    Gray denotes background; foreground points are green, with spatial and additional temporal recoveries highlighted in orange and red.}
    \label{fig:feature-distribution}
\end{figure}

\paragraph{Feature separation and foreground recovery.}
\label{sec:feature-analysis}
We examine how spatial and temporal references change the representation of foreground tissue.
In \cref{fig:feature-distribution}, we visualize decoder features sampled across all 8,640 frames of SUN-SEG Hard-Unseen, comparing an encoder--decoder baseline, the spatial-reference model, and the full model. We sample matched spatial locations and use a shared PCA projection after aligning the independently learned features. The spatial-reference model shows stronger foreground--background separation than the baseline. Orange points mark foreground locations missed by the baseline but recovered by the spatial prediction. Temporal inference recovers additional locations that remain missed by the spatial prediction, highlighted in red.

\section{Conclusion}
\label{sec:conclusion}

We have presented \model{}, a clean and fast framework for streaming video polyp segmentation.
Our model is simple to construct, operates causally with constant memory, and is trained jointly end-to-end.
Of particular note, the single-frame baseline equipped only with our Spatial Reference already outperforms prior multi-frame video methods on SUN-SEG and CVC-ClinicDB, while Temporal Reference further recovers missed foreground regions and improves generalization, particularly on the held-out PolypGen center.
Our Protected Delta rule prevents background signals from corrupting temporal memory over long sequences, improving robustness to background appearance changes.
By carrying recurrent state across the entire sequence with fixed per-frame memory and compute, \model{} pushes the state-of-the-art in online polyp segmentation while running at 85.5 images/s, making it well suited for real-time clinical endoscopy.

{\small
\bibliographystyle{ieeenat_fullname}
\bibliography{references}}
\clearpage

\appendix

\section{Implementation Details}
\label{sec:supp-reproducibility}

\paragraph{Architecture and initialization.}
We encode each frame with Hiera~\citep{ryali2023hiera} and decode its feature pyramid to a 96-channel grid at one-eighth resolution. Spatial Reference estimates 32-channel background statistics on this grid. Temporal Reference maintains four memory heads per location, each with an 8-dimensional key and a 24-dimensional value. We estimate the current-frame reference before reading memory. The readout corrects the frame features, which are decoded with the shared spatial path and current-frame skips.

\paragraph{Video training.}
An episode consists of a history prefix followed by supervised query frames. We replay the prefix to initialize memory before supervising the queries. Table~\ref{tab:supp-video-setup} gives the settings for the full models. We use AdamW, linear warmup followed by cosine decay, bfloat16 autocasting, and gradient clipping at norm 1. We normalize RGB channels with ImageNet statistics. SUN-SEG frames retain their aspect ratio and are padded to the input canvas; CVC-ClinicDB and PolypGen frames are resized to a square.

\begin{table}[ht]
\centering\footnotesize
\setlength{\tabcolsep}{2.6pt}\renewcommand{\arraystretch}{1.10}
\begin{tabular*}{\linewidth}{@{\extracolsep{\fill}}lccc@{}}
\toprule
& SUN-SEG & CVC & PolypGen\\
\midrule
Hiera encoder & Base+ & Small & Small\\
Input side (pixels) & 448 & 352 & 448\\
Query frames & 16 & 4 & 8\\
Prefix lengths & 0/8/32 & 0/4/8 & 0/4/12\\
Episodes per update & 6 & 2 & 2\\
Peak encoder LR & $5\!\times\!10^{-6}$ & $3\!\times\!10^{-6}$ & $3\!\times\!10^{-6}$\\
Peak spatial-head LR & $10^{-4}$ & $10^{-4}$ & $10^{-4}$\\
Peak temporal LR & $10^{-4}$ & $10^{-4}$ & $10^{-4}$\\
Warmup updates & 100 & 46 & 150\\
Schedule length (updates) & 6,120 & 1,380 & 8,100\\
\bottomrule
\end{tabular*}
\caption{\textbf{Video training settings.} }
\label{tab:supp-video-setup}
\end{table}

\paragraph{Supervision.}
On SUN-SEG, the spatial loss supervises query frames and four independently sampled images per episode. We weight refined, coarse, and scale-averaged intermediate mask losses by 1, 0.5, and 0.5. Background BCE has weight 0.1; real and synthetic correspondence losses have weights 0.1 and 0.05. Focused BCE on the final video logits has weight 0.1. Of the 1,024 sampled valid locations per query, we allocate 30\% to spatial errors, 25\% to boundaries, and 25\% to uncertain predictions, filling unused slots at random. The spatial prediction used for selection is detached.
On CVC-ClinicDB and PolypGen we use weighted IoU in the segmentation loss and omit focused BCE. PolypGen adds foreground-only BCE with weight 0.15. We target positive and empty frames in a $3{:}1$ ratio and sample feasible strides from $\{1,2,4,8\}$ with relative weights $\{0.4,0.3,0.2,0.1\}$.

\paragraph{Partitions.}
SUN-SEG provides four evaluation subsets~\citep{ji2022video}. For CVC-ClinicDB~\citep{bernal2015wm}, we keep entire video groups together. Using zero-based sequence IDs, validation uses \texttt{1, 8, 9, 15, 21, 24} (122 frames), and reporting uses \texttt{3, 4, 6, 18, 22, 23} (123 frames). The remaining 17 groups supply 367 training frames. For PolypGen~\citep{ali2023multi}, we train on C1--C5 and  report on eight C6 sequences (324 positive and 108 empty frames).

\paragraph{Inference and scoring.}
We reset memory at each video boundary and otherwise carry it forward one frame at a time. For Dice, we restore FP32 logits to the annotation resolution, apply sigmoid, and threshold at 0.5. We average over all frames, including the first frame and frames with empty masks. An empty prediction against an empty annotation scores one. For pooled SUN-SEG results, every frame has equal weight, irrespective of its subset.

For the separate Kvasir-SEG~\citep{jha2019kvasir} single-frame evaluation, we select the model on 90 validation images and report results on 100 test images.

\paragraph{Throughput.}
We time our backbone and module variants on one RTX~5090 with GPU-resident $448\times448$ RGB inputs, batch size one, and FP32 with TF32 disabled. Each of five rounds starts with a fresh recurrent state and includes 40 warmup frames followed by 100 synchronized, timed frames. We report the median throughput across rounds.

\onecolumn
\section{SUN-SEG Results by Official Subset}
\label{sec:supp-sun-subsets}

Table~\ref{tab:supp-sun-subsets} separates the Seen and Unseen components of SUN-SEG-Easy and SUN-SEG-Hard. Each row reports one method across all four subsets. We report our evaluations of the reproduced methods, except for the daggered STDDNet row, taken from Tables~2 and~3 of its supplement~\citep{chen2025stddnet} (PVTv2-B2). Our SLT-Net reproduction uses PVTv2-B2~\citep{wang2022pvtv2} and its two-stage inference procedure, which can use future frames.

\begin{center}
\footnotesize
\setlength{\tabcolsep}{5pt}\renewcommand{\arraystretch}{1.06}
\begin{tabular*}{.95\linewidth}{@{\extracolsep{\fill}}l*{8}{c}@{}}
\toprule
Method & \multicolumn{4}{c}{\textbf{Easy-Seen}} & \multicolumn{4}{c}{\textbf{Easy-Unseen}}\\
\cmidrule(lr){2-5}\cmidrule(lr){6-9}
& $S_\alpha$ & $E_\phi^{mn}$ & $F_\beta^w$ & Dice & $S_\alpha$ & $E_\phi^{mn}$ & $F_\beta^w$ & Dice\\
\midrule
ZoomNeXt~\citep{pang2024zoomnext} & 93.46 & 95.68 & 89.98 & 91.07 & 81.49 & 82.23 & 72.11 & 72.64 \\
SLT-Net~\citep{cheng2022implicit} & 93.55 & \cellcolor[HTML]{EAF6EE}96.83 & 89.98 & 91.63 & 84.97 & 89.40 & 78.13 & 79.59 \\
VideoMamba~\citep{li2024videomamba} & 87.11 & 90.58 & 63.99 & 85.16 & 81.36 & 83.87 & 58.46 & 73.24 \\
\addlinespace[1.8pt]
WeakPolyp~\citep{wei2023weakpolyp} & 93.73 & 96.66 & 89.44 & 91.72 & 87.24 & 90.59 & 79.52 & 81.99 \\
PraNet~\citep{fan2020pranet} & 93.99 & \cellcolor[HTML]{EAF6EE}96.83 & 89.85 & 92.09 & 85.16 & 89.34 & 76.73 & 78.96 \\
PraNetV2~\citep{hu2026pranet} & 92.84 & 95.89 & 88.63 & 90.36 & 85.22 & 87.75 & 76.83 & 78.42 \\
VP-SAM~\citep{fang2024vp} & 90.61 & 93.73 & 84.61 & 86.56 & 75.99 & 79.33 & 62.11 & 63.74 \\
\addlinespace[1.8pt]
PNS+~\citep{ji2022video} & 92.57 & 93.34 & 85.13 & 88.80 & 79.49 & 77.95 & 65.66 & 68.05 \\
MAST~\citep{chen2024mast} & 93.33 & 96.58 & 89.69 & 91.11 & 82.64 & 86.85 & 74.63 & 75.86 \\
SALI~\citep{hu2024sali} & 93.52 & 96.71 & 89.92 & 91.44 & 83.11 & 87.55 & 74.21 & 76.18 \\
STDDNet$^{\dagger}$~\citep{chen2025stddnet} & 94.12 & \cellcolor[HTML]{DAF0E3}\textbf{96.93} & \cellcolor[HTML]{DAF0E3}\textbf{91.22} & 91.80 & 85.56 & 89.92 & 78.93 & 79.91 \\
\addlinespace[1.8pt]
\textbf{\model{}}\,\singleframe{} & \cellcolor[HTML]{EAF6EE}94.43 & 96.63 & \cellcolor[HTML]{EAF6EE}90.59 & \cellcolor[HTML]{EAF6EE}92.44 & \cellcolor[HTML]{EAF6EE}88.32 & \cellcolor[HTML]{EAF6EE}90.73 & \cellcolor[HTML]{EAF6EE}81.35 & \cellcolor[HTML]{EAF6EE}83.20 \\
\textbf{\model{}} & \cellcolor[HTML]{DAF0E3}\textbf{95.00} & 96.50 & 89.69 & \cellcolor[HTML]{DAF0E3}\textbf{92.99} & \cellcolor[HTML]{DAF0E3}\textbf{89.49} & \cellcolor[HTML]{DAF0E3}\textbf{90.86} & \cellcolor[HTML]{DAF0E3}\textbf{81.41} & \cellcolor[HTML]{DAF0E3}\textbf{84.47} \\
\midrule\addlinespace[3pt]
Method & \multicolumn{4}{c}{\textbf{Hard-Seen}} & \multicolumn{4}{c}{\textbf{Hard-Unseen}}\\
\cmidrule(lr){2-5}\cmidrule(lr){6-9}
& $S_\alpha$ & $E_\phi^{mn}$ & $F_\beta^w$ & Dice & $S_\alpha$ & $E_\phi^{mn}$ & $F_\beta^w$ & Dice\\
\midrule
ZoomNeXt~\citep{pang2024zoomnext} & 90.86 & 93.98 & 86.52 & 87.84 & 82.76 & 83.46 & 72.57 & 73.62 \\
SLT-Net~\citep{cheng2022implicit} & 90.47 & 95.03 & 85.58 & 87.87 & 86.58 & 91.70 & 78.77 & 81.50 \\
VideoMamba~\citep{li2024videomamba} & 83.36 & 87.38 & 57.59 & 78.72 & 81.00 & 85.13 & 56.82 & 73.94 \\
\addlinespace[1.8pt]
WeakPolyp~\citep{wei2023weakpolyp} & 91.38 & 94.74 & 85.81 & 88.12 & 87.55 & 91.16 & 78.75 & 82.03 \\
PraNet~\citep{fan2020pranet} & 92.16 & 95.63 & 87.11 & 89.55 & 86.44 & 90.54 & 77.51 & 80.75 \\
PraNetV2~\citep{hu2026pranet} & 91.99 & 95.63 & 86.88 & 89.26 & 84.82 & 87.94 & 75.80 & 78.02 \\
VP-SAM~\citep{fang2024vp} & 85.63 & 89.69 & 77.75 & 79.64 & 75.27 & 78.99 & 59.56 & 61.74 \\
\addlinespace[1.8pt]
PNS+~\citep{ji2022video} & 88.56 & 89.75 & 78.93 & 83.20 & 79.39 & 78.38 & 64.08 & 67.53 \\
MAST~\citep{chen2024mast} & 89.87 & 94.33 & 85.14 & 86.97 & 84.68 & 90.02 & 75.93 & 78.12 \\
SALI~\citep{hu2024sali} & 89.42 & 93.28 & 83.71 & 86.03 & 85.40 & 90.05 & 76.07 & 79.13 \\
STDDNet$^{\dagger}$~\citep{chen2025stddnet} & 91.22 & 94.81 & 87.31 & 88.35 & 86.27 & 90.51 & 79.33 & 80.82 \\
\addlinespace[1.8pt]
\textbf{\model{}}\,\singleframe{} & \cellcolor[HTML]{EAF6EE}93.46 & \cellcolor[HTML]{DAF0E3}\textbf{96.20} & \cellcolor[HTML]{DAF0E3}\textbf{89.20} & \cellcolor[HTML]{EAF6EE}91.18 & \cellcolor[HTML]{EAF6EE}89.52 & \cellcolor[HTML]{EAF6EE}92.38 & \cellcolor[HTML]{DAF0E3}\textbf{82.36} & \cellcolor[HTML]{EAF6EE}84.99 \\
\textbf{\model{}} & \cellcolor[HTML]{DAF0E3}\textbf{94.21} & \cellcolor[HTML]{EAF6EE}95.84 & \cellcolor[HTML]{EAF6EE}88.03 & \cellcolor[HTML]{DAF0E3}\textbf{91.68} & \cellcolor[HTML]{DAF0E3}\textbf{90.70} & \cellcolor[HTML]{DAF0E3}\textbf{92.42} & \cellcolor[HTML]{EAF6EE}82.18 & \cellcolor[HTML]{DAF0E3}\textbf{86.44} \\
\bottomrule
\end{tabular*}
\captionof{table}{\textbf{Segmentation results on the four official SUN-SEG subsets} (\%).\singleframe denotes our single-frame model; $^\dagger$ denotes published results.}
\label{tab:supp-sun-subsets}
\end{center}

\end{document}